\documentclass[letterpaper, 10 pt, conference]{ieeeconf}

\IEEEoverridecommandlockouts
\usepackage{graphicx}
\graphicspath{{figs/}}
\usepackage{amsmath}
\usepackage{amssymb}
\usepackage{times}
\usepackage{url}
\usepackage{xcolor}

\title{\LARGE \bf
Actively Detachable Surgical Tool Modules for the Surgenoid: \\
Toward Skin-Surgery Tasks with General-Purpose Robots
}

\author{%
\authorblockN{Michitoshi Tsubaki$^{1}$, Tasuku Makabe$^{2}$, Shun Hasegawa$^{2}$, Sonnhyo Kim$^{2}$, Kento Kawaharazuka$^{2}$,}
\authorblockN{Akihiro Miki$^{2}$, Yoshiki Obinata$^{2}$, Iori Yanokura$^{2}$ and Kei Okada$^{2}$}
\thanks{$^{1}$Michitoshi Tsubaki is with Graduate School of Interdisciplinary Information Studies,
        the University of Tokyo, Tokyo 113-0033, Japan. \texttt{tsubaki@jsk.t.u-tokyo.ac.jp}.
        $^{2}$T. Makabe, S. Hasegawa, S. Kim, K. Kawaharazuka, A. Miki, Y. Obinata, I. Yanokura and K. Okada are with Graduate School of Information Science and Technology, 
        the University of Tokyo, Tokyo 113-8656, Japan. \texttt{[makabe, hasegawa, s-kim, kawaharazuka, miki, obinata, yanokura, k-okada]@jsk.imi.i.u-tokyo.ac.jp}.
}
}

\begin{document}

\maketitle
\thispagestyle{empty}
\pagestyle{empty}

\begin{abstract}
While much research on robotic surgery has focused on laparoscopic systems,
we present a platform for “Surgenoid,” a concept in which general-purpose robots perform surgical procedures.
Since fine manipulation requires stable tool fixation while multistep procedures require tool exchange, we developed an actively detachable surgical tool module using a screw coupling interface.
Based on a classification of surgical tools by actuation mechanism and six basic surgical skills,
we fabricated modules for a scalpel, forceps, scissors, and a Hegar needle holder.
Nextage Open performed needle manipulation, knot-tying-related thread manipulation, and thread cutting, whereas myCobot 280 used a scalpel module.
On Nextage Open, the complete attachment and detachment sequences took 30.5~s and 31.5~s, respectively, including 6.0~s and 4.8~s of side-gear actuation.
The optimized linkage increased the mean axial needle-slip force from 1.84 ± 0.36 N to 4.66 ± 2.19 N (p = 0.028).
These demonstrations show cross-platform operation and online tool exchange.

\end{abstract}

\section{INTRODUCTION}

Many studies on autonomous robotic surgery have focused on laparoscopic procedures using platforms such as the da Vinci Research Kit (dVRK)~\cite{6907809} and dVRK-Si~\cite{11025986}~\cite{d2021autonomous, colan2023openrst, kawaharazuka2024fls, kim2024surgical, kim2025srt}.
Such laparoscopic robotic systems enable minimally invasive procedures but are specialized in a limited range of surgical operations.
In contrast, general-purpose and humanoid robots can use tools designed for doctors and work in several clinical spaces~\cite{liang2026invivo,liu2026humanoid}.
For example, surface-access procedures such as skin surgery are a relevant target because they are performed in locations ranging from operating rooms to outpatient procedure rooms and require different surgical tools across procedural phases.
In addition, humanoids and general-purpose robots have recently become increasingly affordable, enabling easy implementation.
These advantages motivate us to use general-purpose robots for surgery.
We refer to this research concept as ``Surgenoid.''

\begin{figure}[tb]
    \centering
    \includegraphics[width=\linewidth]{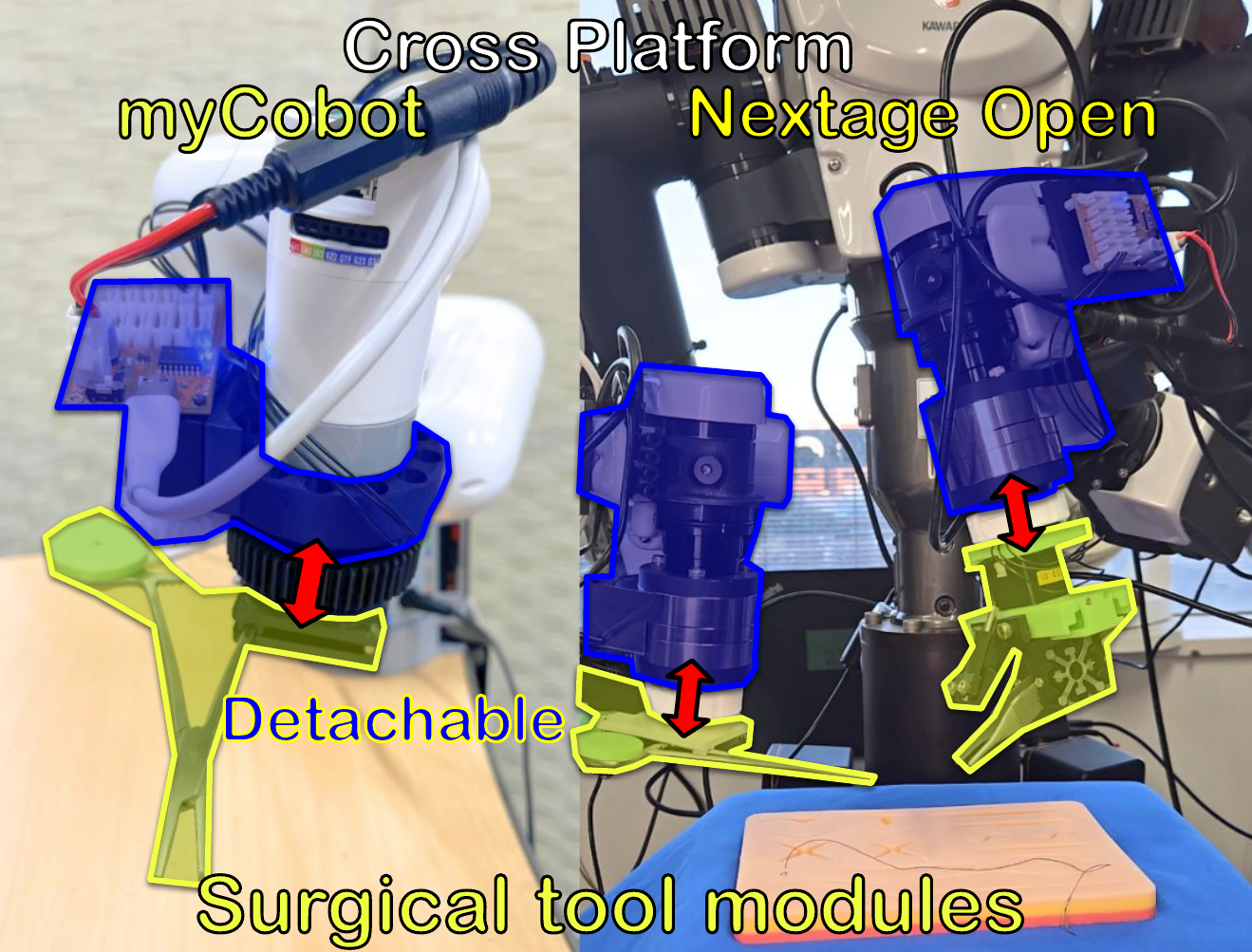}
    \caption{Detachable surgical tool modules with a screw coupling interface mounted on robots. Red arrows indicate detachable connections enabling tool exchange during surgical tasks.}
    \label{fig:main}
\end{figure}

Regarding surgical research using general-purpose robots, Atar et al.~\cite{atar2025humanoid} teleoperated a Unitree G1 equipped with dexterous five-fingered hands to perform seven clinical tasks.
Across 16 suturing trials, the insertion, release and extraction stages achieved success rates of 50.0\%, 93.7\% and 100\%, respectively.
The overall success rate was 43.8\%, and the mean completion time was 141~s.
Undesired needle reorientation during tissue passage was a primary failure mode at the insertion stage.
Liang et al.~\cite{liang2026invivo} demonstrated in vivo feasibility by teleoperating a Unitree G1 equipped with wrist-mounted laparoscopic tools in two porcine cholecystectomies. 
Their benchtop evaluation showed that errors in tool modeling and remote center of motion (RCM) localization limited tool-tip motion accuracy, particularly during curved motions.

For tasks requiring high positional accuracy, such as needle manipulation, we expect mechanical attachment of a tool module to provide more reliable tool retention than holding the tool with a dexterous hand.
In addition, surgeons perform tasks by switching among multiple tools or using their fingers as appropriate for each task phase.
Therefore, a surgical tool interface for general-purpose robots must provide both stable fixation and efficient tool exchange.

In this study, we propose a surgical tool module system for skin surgery that supports active attachment and detachment through a screw coupling interface with stable fixation~\cite{ScrewLockCI:Makabe:SII2026}.
First, we classified surgical tools used in skin surgery by drive mechanism and basic surgical skill to establish guidelines for selecting tools for module development.
We achieved reliable tool retention by using a screw coupling interface~\cite{ScrewLockCI:Makabe:SII2026}. In addition, we added an active attachment and detachment mechanism in which a motor drives the side gear for exchange capability.

The key contributions of this paper are as follows.

\begin{enumerate}
    \item The fabrication of four representative surgical tool modules based on a mechanism–skill matrix and evaluation of their feasibility.
    \item An actively detachable motor-driven screw-coupling interface and a common command interface system.
    \item Demonstrations on two robot platforms and quantitative validation of the needle-holder linkage and attachment/detachment time.
\end{enumerate}

\section{CLASSIFICATION OF SURGICAL TOOLS}\label{sec:classification}
To establish guidelines for designing the modules, we classified the surgical tools used in skin surgery that are listed in~\cite{grande1989instrumentation}.
Based on their mechanisms, we categorized these tools into three main types: fixed-type (F; DoF: 0), pinching-type (P; DoF: 1, finger-pad operation) and hinged-type (H; DoF: 1, ring-handle operation), as well as an additional ``other'' category.
Fixed-type tools have no moving parts.
Pinching-type tools have a one-degree-of-freedom mechanism that opens and closes through a finger-pinching motion.
Surgeons hold hinged-type tools by their finger rings and open and close them like scissors.
From a functional perspective, surgical procedures comprise six basic surgical skills: incision, dissection, suturing, knot tying, hemostasis and grasping/retraction~\cite{oram2006basic}.

\begin{figure}[tb]
    \centering
    \includegraphics[width=\linewidth]{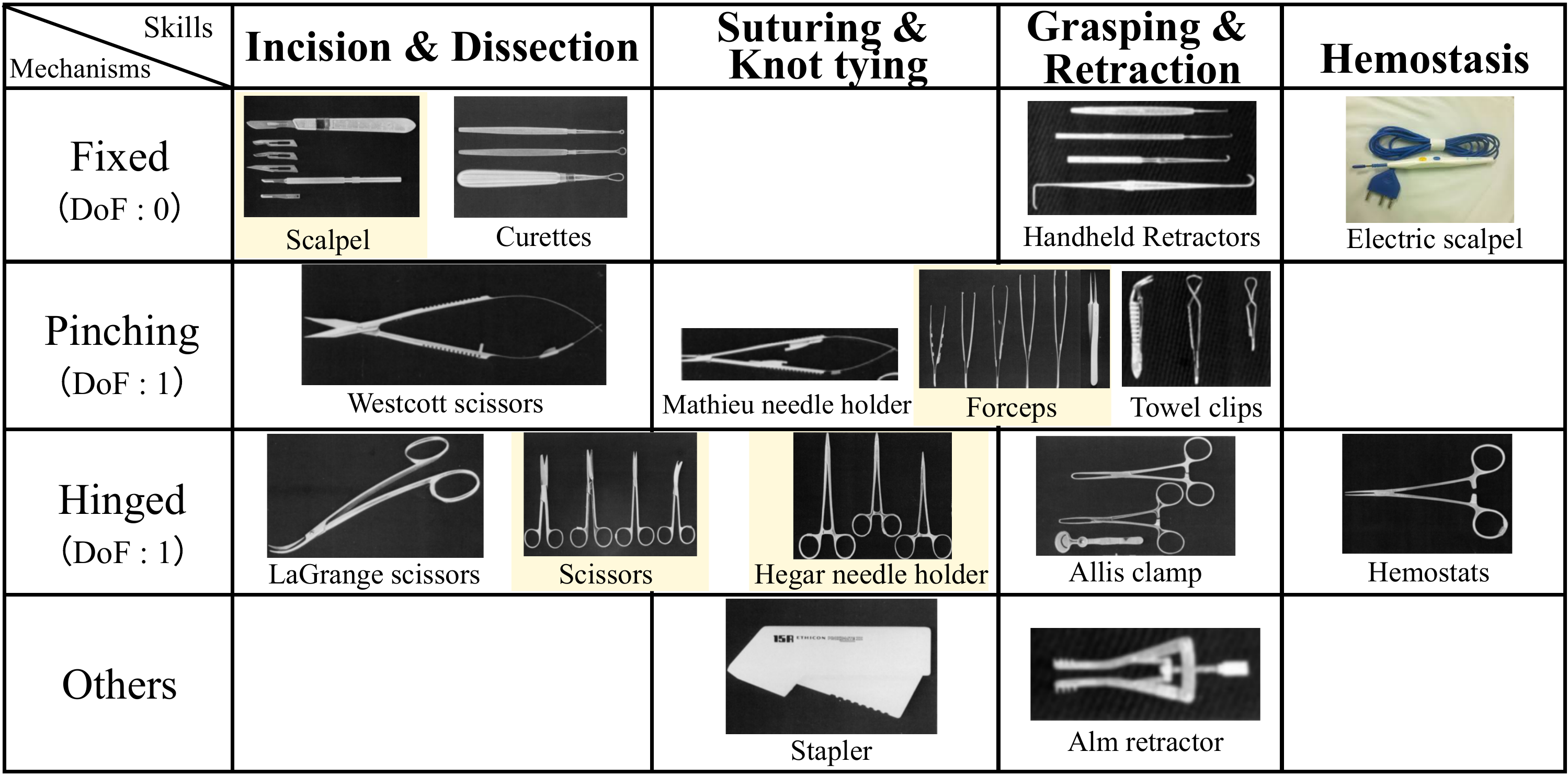}
    \caption{Systematic classification of surgical tools and the coverage of the proposed tool modules. The matrix categorizes the skin-surgery tools listed in~\cite{grande1989instrumentation} by drive mechanism and basic surgical skill. The tools highlighted in pale yellow are the four representative modules developed in this study: a scalpel, forceps, scissors, and a Hegar needle holder.}
    \label{fig:tool_skill_matrix}
\end{figure}

Fig.~\ref{fig:tool_skill_matrix} shows the results of the classification based on these two criteria.

These basic skills form common building blocks of skin-surgery procedures. 
Therefore, a single robot that can selectively use the corresponding tools can provide a platform for performing such procedures.
We selected four representative tools to cover a broad range of mechanism types and basic surgical skills: a scalpel (fixed-type, for incision), forceps (pinching-type, for grasping), scissors (hinged-type, for incision) and a needle holder (hinged-type, for suturing).
Hemostats are considered covered at the mechanism level by the needle-holder module because they use the same ring-handled hinged mechanism and can be accommodated through dimensional adaptation.
In the following sections, we use these four tools as examples to describe the design approach for surgical tool modules.

\section{DESIGN}\label{sec:mechanical_design}

\subsection{General Design Requirements for Surgical Tool Modules}
One of the primary concerns in designing surgical tool modules, particularly for dual-arm systems, is the limited workspace and consequent interference between the left and right tools.
To reduce the risk of collisions and ensure dexterity during fine surgical manipulation, we prioritized a compact design for all modules.

\subsection{Design of Hinged-Type Tools}\label{subsec:mechanical_optimization}

\begin{figure}[tb]
  \centering
  \includegraphics[width=\linewidth]{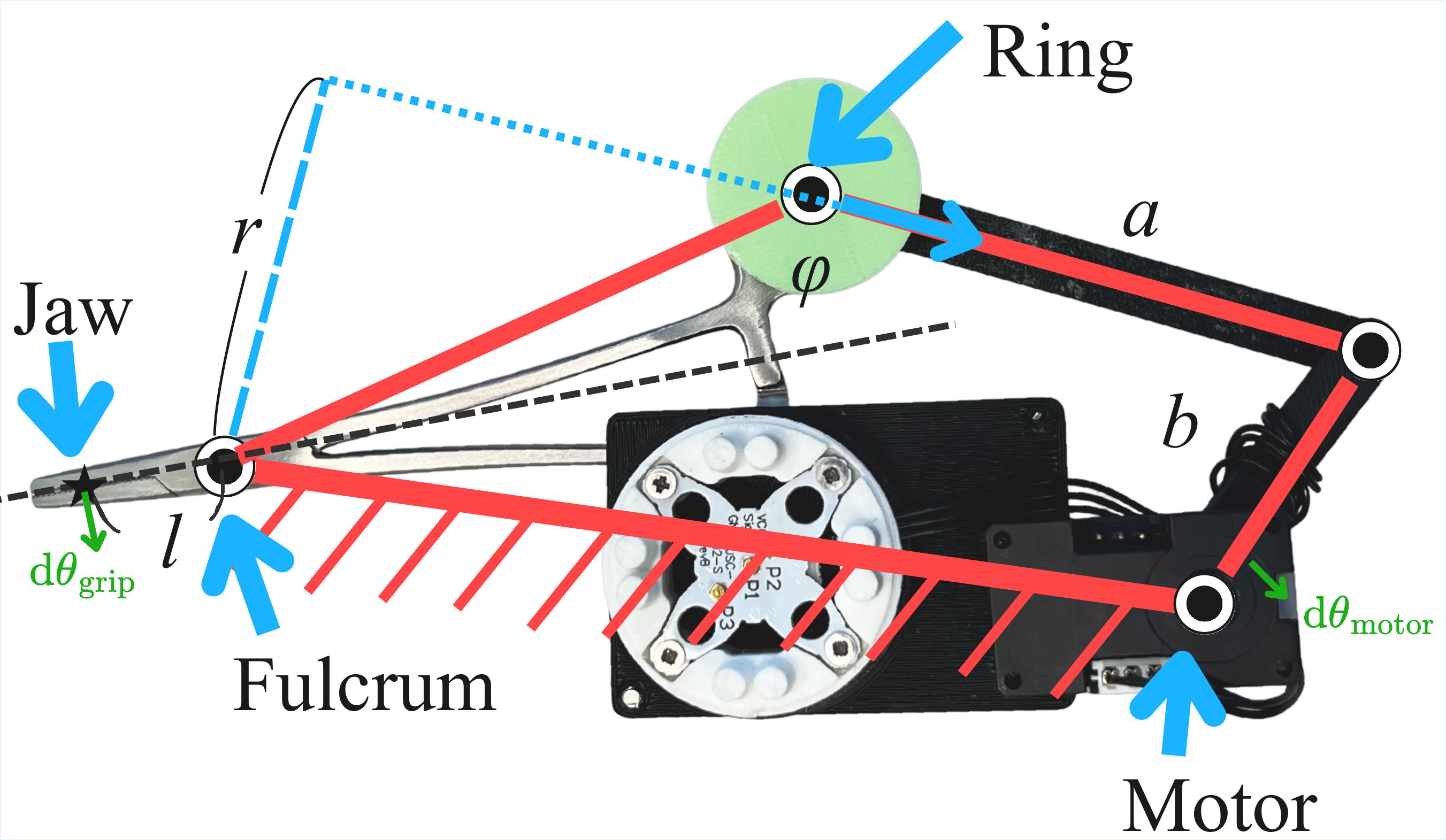}
  \caption{Schematic of the four-bar linkage mechanism for the needle holder. $a$ denotes the follower-link length, $b$ denotes the drive-link length, $r$ denotes the moment arm and the hatched area represents the fixed part.}
  \label{fig:linkage_mechanism}
\end{figure}

We selected a Hegar needle holder and scissors as representatives.
We adopted a four-bar linkage as the drive mechanism to convert motor rotation into opening and closing of the instrument rings.
Fig.~\ref{fig:linkage_mechanism} shows a schematic of the mechanism.

Holding a surgical needle with a needle holder requires a high grasping force.
If the grasping force is insufficient, the needle can rotate within the jaws and deviate from its intended trajectory through the tissue.
Therefore, sufficient grasping force is essential for stable needle manipulation.

We therefore optimized the four-bar linkage to maximize the Mechanical Advantage (MA) in converting motor torque into grasping force.

From the principle of virtual work, the following relationship holds
\begin{equation}
  \tau_{\text{motor}} \cdot d\theta_{\text{motor}} = F_{\text{jaw}} \cdot ds_{\text{jaw}},
\end{equation}
where $\tau_{\text{motor}}$ is the motor torque, $d\theta_{\text{motor}}$ is the infinitesimal angular displacement of the motor, $F_{\text{jaw}}$ is the grasping force and $ds_{\text{jaw}}$ is the infinitesimal displacement of the grasping point.
We express $ds_{\text{jaw}}$ as follows
\begin{equation}
  ds_{\text{jaw}} = l \cdot d\theta_{\text{grip}},
\end{equation}
where $l$ is the distance from the fulcrum to the grasping point and $d\theta_{\text{grip}}$ is the infinitesimal change in the jaw opening angle.
Consequently, we define MA as the ratio of the output torque about the jaw fulcrum to the input motor torque,
\begin{equation}\label{eq:ma}
  \text{MA} = \left|\frac{l F_{\text{jaw}}}{\tau_{\text{motor}}}\right| = \left|\frac{l\,d\theta_{\text{motor}}}{ds_{\text{jaw}}}\right| = \left|\frac{d\theta_{\text{motor}}}{d\theta_{\text{grip}}}\right|.
\end{equation}

Using MA as the objective function, we formulated the following maximization problem to determine the optimal link lengths $a$ and $b$
\begin{equation}
  \begin{aligned}
    \text{maximize} \quad & \text{MA}(a,b) = \left|\frac{d\theta_{\text{motor}}}{d\theta_{\text{grip}}}\right| \\
    \text{subject to} \quad & 30 \leq a, b \leq 150 \text{ mm} \\
    & g_1(a, b): \text{Triangle inequality} \\
    & g_2(a, b): \text{Link angle at the ring}~\phi < 180^\circ \\
    & g_3(a, b): \text{Tool-body collision avoidance} \\
    & g_4(a, b): \text{Compactness } (x < x_{\rm{motor}} + 25 \text{ mm}) \\
    & g_5(a, b): \text{Jaw opening range } \geq 20^\circ
  \end{aligned}
\end{equation}

We solved the optimization problem by exhaustive search over a $120 \times 120$ grid in the design-variable space.
We obtained an optimal configuration of $(a, b) = (80.4, 30.0)$~mm with a maximum MA of $2.573$.
The value $b=30.0$~mm was the lower bound imposed by the manufacturing constraint.

\subsection{Design of Pinching-Type Tools and Grippers}

When performing surgical procedures on the skin, such as suturing, surgeons use both surgical tools and their fingers.
In particular, surgeons manipulate the suture with their fingers when tying knots.
Therefore, grippers are useful for reproducing surgeons' manual techniques.
When using forceps, a representative pinching-type tool, surgeons pinch the sides of the instrument between their finger pads.
Inspired by this action, we designed pinching-type tool modules in which a gripper squeezes the tool to actuate it.
The gripper modules are equipped with a 4-mm-diameter microcamera positioned to capture the opening and closing of the forceps.

\subsection{Design of Fixed-Type Tools}
We selected a scalpel as a representative fixed-type surgical tool.
The handle of the scalpel has a geometry similar to that of the forceps.
To promote component commonality in the system design, we also modularized the scalpel by fixing it to the base of the gripper.

\subsection{Active Attachment and Detachment Using the Screw Coupling Interface}

\begin{figure}[tb]
  \centering
  \includegraphics[width=\linewidth]{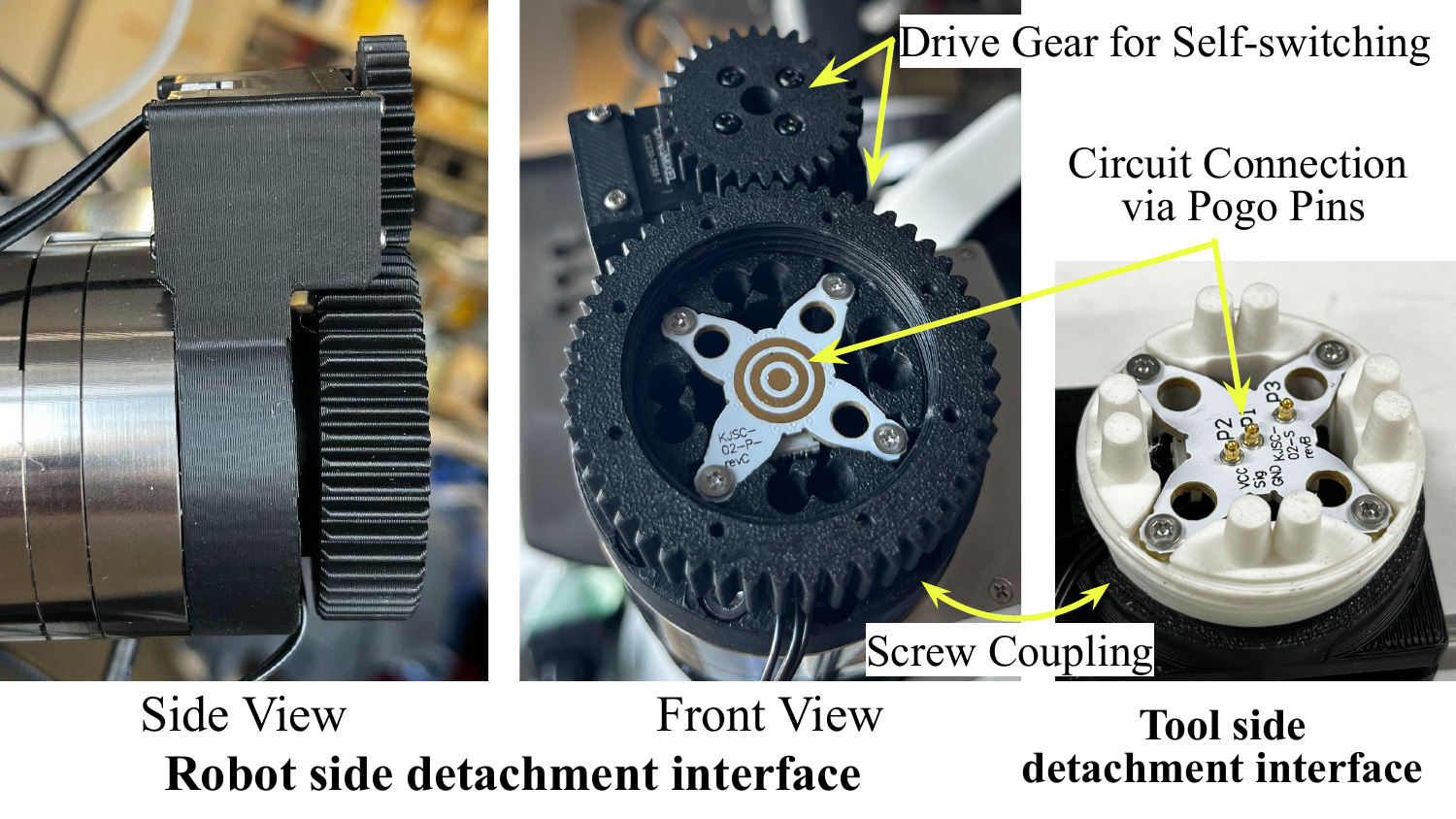}
  \caption{Overview of the detachable screw coupling interface. The screw coupling interface mechanically joins the tool module to the robot. An additional side-mounted gear enables active attachment and detachment. Pogo pins provide the electrical connection.}
  \label{fig:detachment_module}
\end{figure}

Because surgical tasks involve small-scale motions, surgical tool modules require high positional accuracy.
Therefore, they require fixation stability and tool exchange capability.

In this study, we addressed the trade-off between fixation stability and tool exchange capability by adding an active attachment and detachment mechanism to the screw coupling interface reported in~\cite{ScrewLockCI:Makabe:SII2026}.
Here, we use ``active attachment and detachment'' to mean that a task program can command coupling and separation online since surgical tasks require tool changes between task steps.
Fig.~\ref{fig:detachment_module} provides an overview of the proposed detachment mechanism.

The interface consists of an external thread on the tool side and an internal thread on the robot side.
Both threaded components were 3D-printed in PLA.
We extended the screw coupling reported in~\cite{ScrewLockCI:Makabe:SII2026} by adding a side gear to the internally threaded component and a dedicated motor to drive the gear.
The additional side-mounted gear enables active attachment and detachment, and pogo pins provide the electrical connection.

\section{System}

\begin{figure}[tb]
  \centering
  \includegraphics[width=\linewidth]{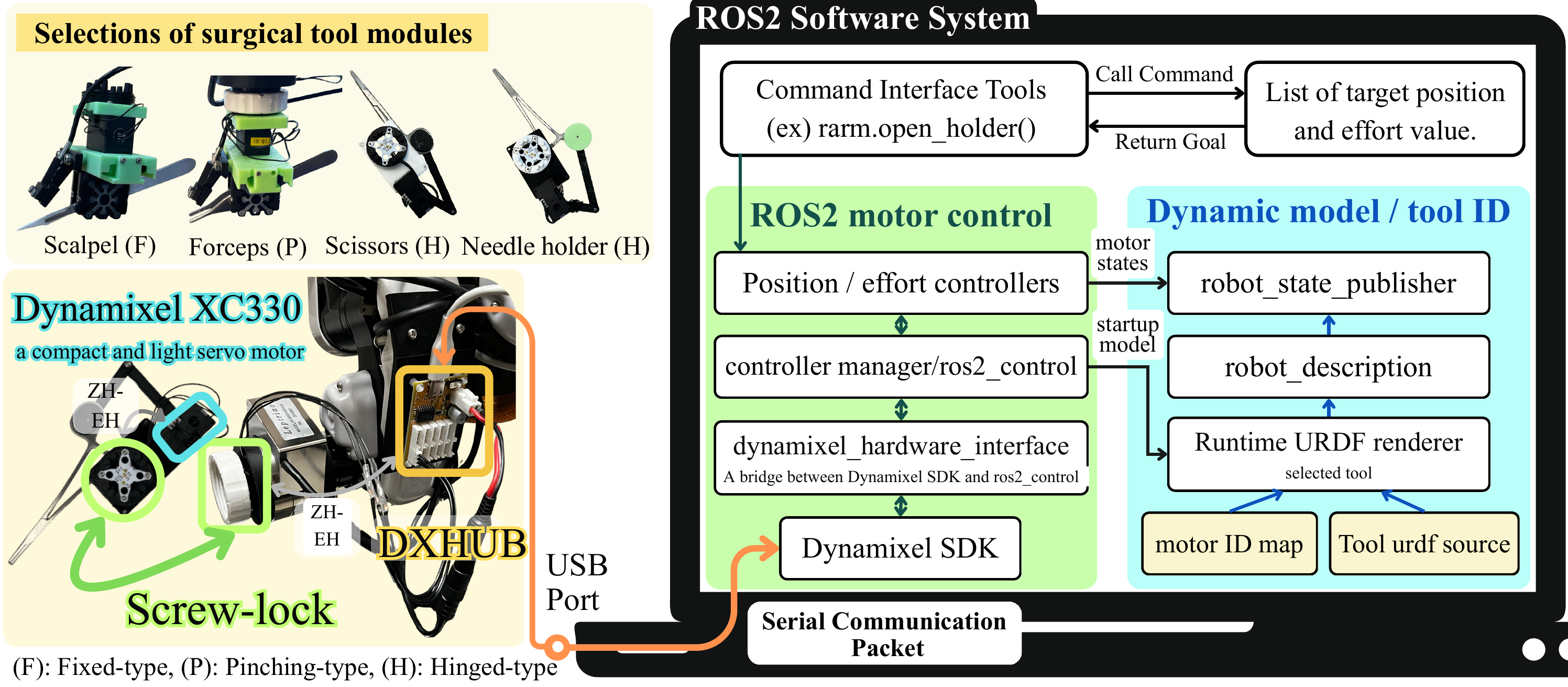}
  \caption{Overview of the hardware and software system configuration. (Top left) Developed surgical tool modules and the basic surgical skills they cover. F, P and H denote fixed-type, pinching-type and hinged-type tools, respectively. (Bottom left) Hardware configuration using the screw coupling interface and Dynamixel XC330 actuators. (Right) Software architecture from high-level command interfaces through ROS 2-based motor control to serial communication.}
    \label{fig:detachable_system}
\end{figure}

Fig.~\ref{fig:detachable_system} shows the configuration of the proposed system.
The system consists of surgical tool modules equipped with an active attachment and detachment mechanism, mounting adapters for each robot, and a software system that provides a common command interface for tool operation and exchange.

\subsection{Hardware and Software Layer}

We developed multiple surgical tool modules that operate through a common interface.
In addition, we can extend the module designs mechanically to cover the types of surgical tools shown in Fig.~\ref{fig:tool_skill_matrix}.

We adopted compact Dynamixel XC330-T288-T servo motors.
A DXHUB board on the robot side supplies power and provides the serial communication interface for the module motors.
We implemented motor control using ROS~2, ros2\_control and the Dynamixel SDK.
At startup, the software package uses the selected side and tool to generate a tool URDF containing the ros2\_control hardware configuration and Dynamixel IDs.

\subsection{Application Layer: Tool Exchange Interface}

As shown in the upper right of Fig.~\ref{fig:detachable_system}, we developed a system that uses a mounting adapter and control wrapper for each robot to operate surgical tool modules through a common command interface.
The common command interface supports tool actuation and attachment/detachment, including updates to the robot model and end-effector coordinate frame and automatic restarting of the ROS~2 launch process, without manual intervention.
We implemented application interfaces in Python and EusLisp~\cite{toshihiro1990euslisp}.

\section{Experiments}

\subsection{Cross-Platform Robot Experiments Using Several Tools}

To demonstrate cross-platform compatibility within the Surgenoid framework using a common screw coupling interface,
we conducted experiments with Nextage Open~\cite{Nextage}, a bimanual humanoid robot, and myCobot 280~\cite{MyCobot}, a low-cost single-arm robot.
The needle-holder, scissors, forceps and scalpel modules weighed 94.8, 102.2, 111.2 and 109.7 g, respectively. Including the 88.30-g robot-side interface, their installed masses corresponded to 73.2--79.8\% of the myCobot 280 payload (250~g).
Nextage Open performed needle manipulation with the needle holder using preprogrammed motions, autonomous thread cutting with the scissors incorporating perception, and teleoperated manipulation related to knot tying with the forceps.
myCobot 280 operated a scalpel module equipped with a mock blade using preprogrammed motions to deform and incise tofu.
To avoid using a sharp blade, we selected tofu as a compliant material that the mock blade could deform and incise.

\subsection{Online Active Tool Attachment and Detachment}
After task completion, we positioned the robot at a predefined docking pose and separated the robot from the tool by sending a current command to the side-gear motor.
For attachment to the next tool, we drove the side gear in the opposite direction to mechanically couple the tool to the robot and establish electrical contact through the pogo pins.
For each tool exchange, we issued commands for actuation and controller restart through the attach-tool or detach-tool commands.

\subsection{Validation of the Linkage Optimization}

To validate the four-bar linkage optimization, we measured the needle-holder slip force in five trials for each of the initial and optimized linkage configurations using the same target effort and closing angle.
We compared the two configurations using a two-sided Mann--Whitney $U$ test and set the significance level to 0.05.

\subsection{Target Effort and Needle Slip-Force Characterization}

To evaluate the relationship between target effort and needle slip force, we used a force gauge to measure the force required to displace a suture needle along its longitudinal axis while the needle holder held it.
Target effort is a torque-equivalent command converted to a goal current limit using the rated stall torque-to-current ratio ($1.15~\mathrm{N\,m/A}$), rather than measured output torque.
We performed five trials for each combination of three target effort levels, expressed in $\mathrm{N\,m}$, and three target closing angles, expressed in radians, for a total of 45 trials.
We defined ``slip force'' as the maximum force recorded when the needle began to slip within the jaws.

\begin{figure}[tb]
  \centering
  \includegraphics[width=0.6\linewidth]{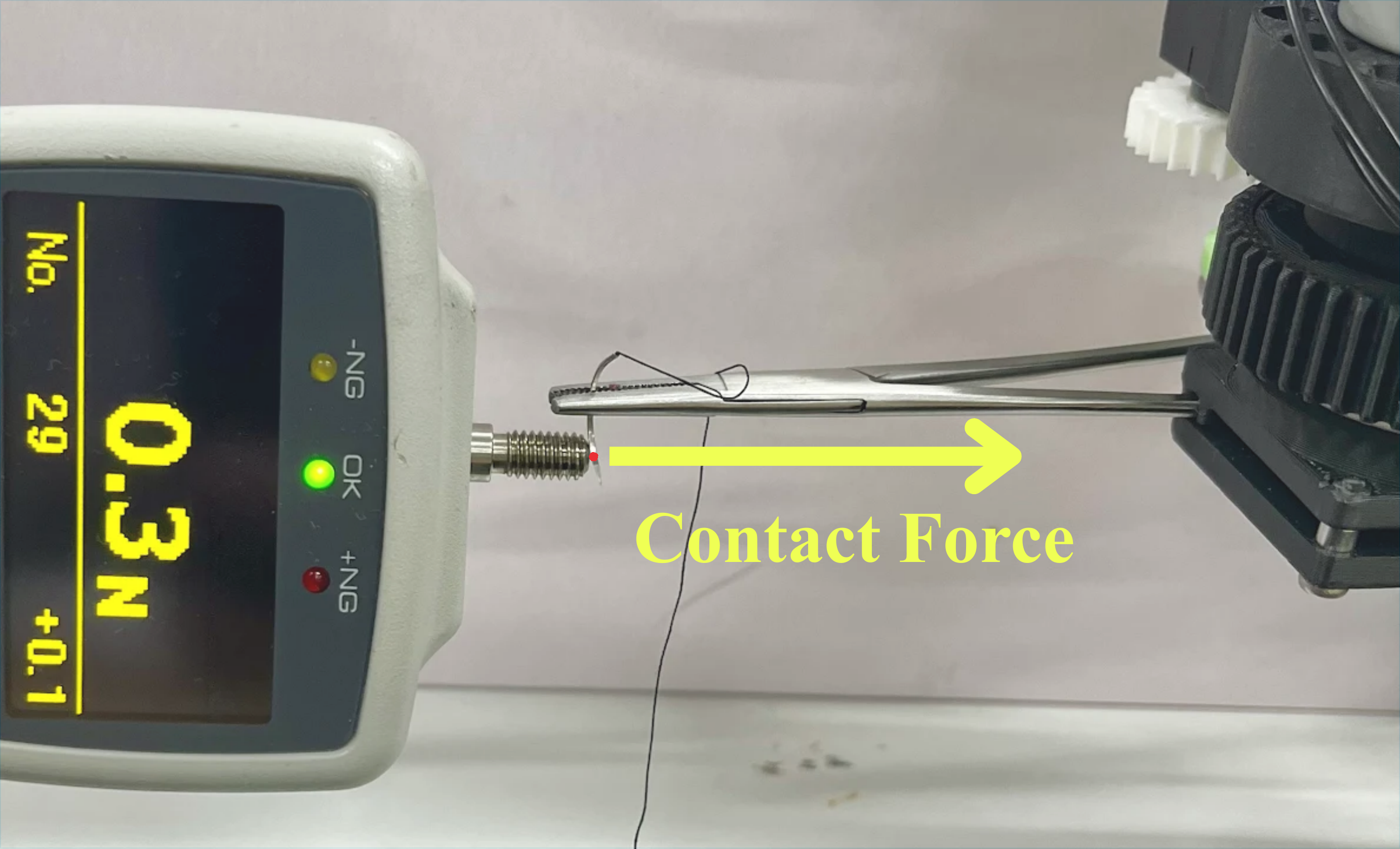}
  \caption{Setup for the slip-force measurement experiment. The needle holder grasps a suture needle while the force gauge measures the force required to displace the needle axially.}
  \label{fig:slip_experiments}
\end{figure}

\section{RESULTS}

\subsection{Results of Cross-Platform Robot Experiments}
\begin{figure}[tb]
  \centering
  \includegraphics[width=\linewidth]{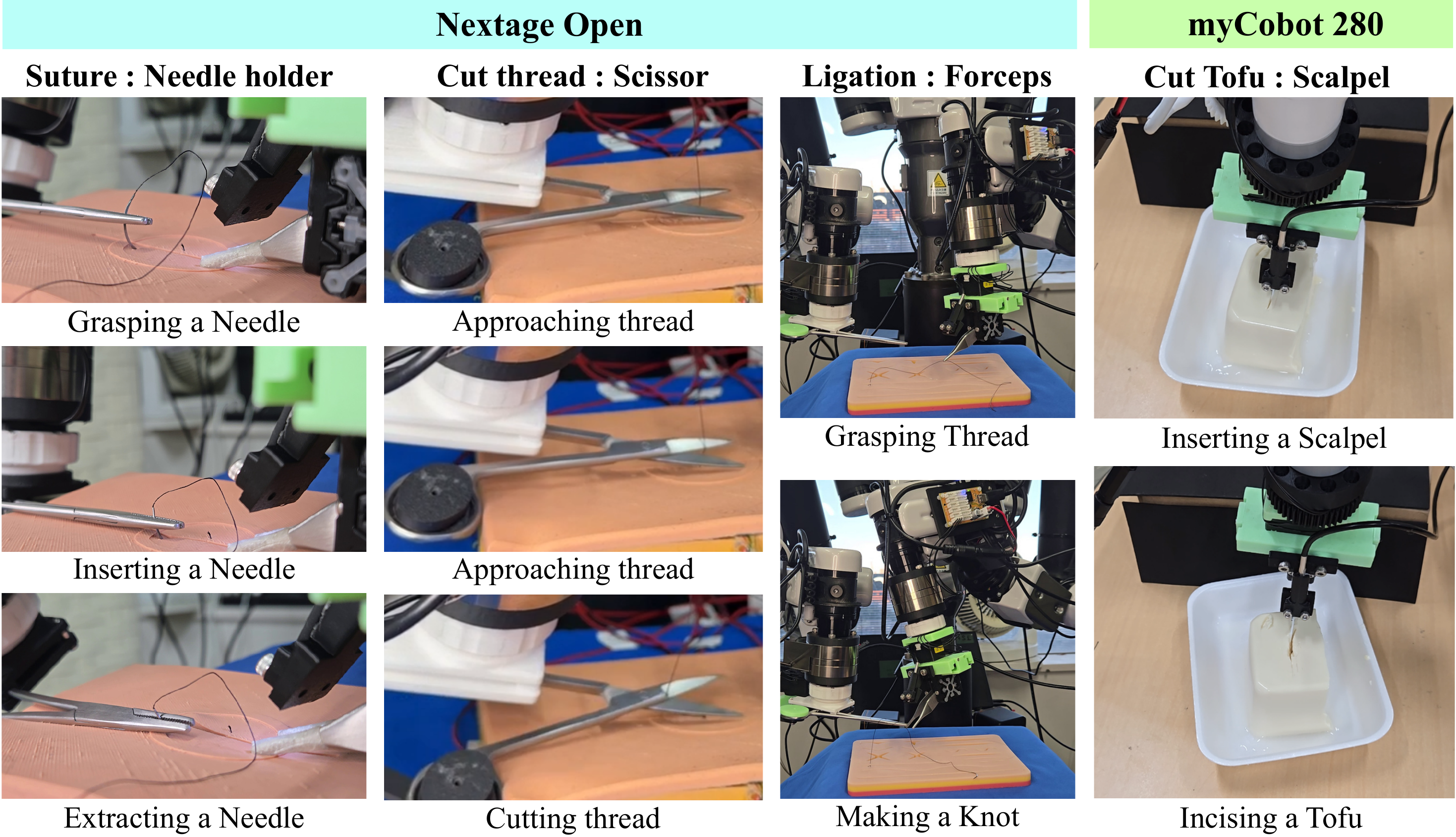}
  \caption{The left side shows Nextage Open performing needle extraction with a needle holder, thread cutting with scissors and manipulation related to knot tying with forceps. The right side shows myCobot 280 using a scalpel module equipped with a mock blade to cut tofu.}
  \label{fig:detachable_task}
\end{figure}

Fig.~\ref{fig:detachable_task} shows examples of Nextage Open performing needle manipulation, thread cutting and manipulation related to knot tying and myCobot 280 using a scalpel module equipped with a mock blade.
For needle manipulation, Nextage Open followed trajectories based on a surgical textbook, grasping a suture needle with the needle holder, inserting it into a suture pad and extracting it from the other side.
For thread cutting, it approached the thread with the scissors open, used its wrist force sensor to detect tension in the thread and then closed the blades.
Nextage Open grasped and pulled the thread with the forceps to form a knot by teleoperation.
myCobot 280 executed a preprogrammed motion that inserted the mock blade into the tofu and moved it through the tofu to make an incision.

\subsection{Results of Active Tool Attachment and Detachment}

\begin{figure}[tb]
  \centering
  \includegraphics[width=\linewidth]{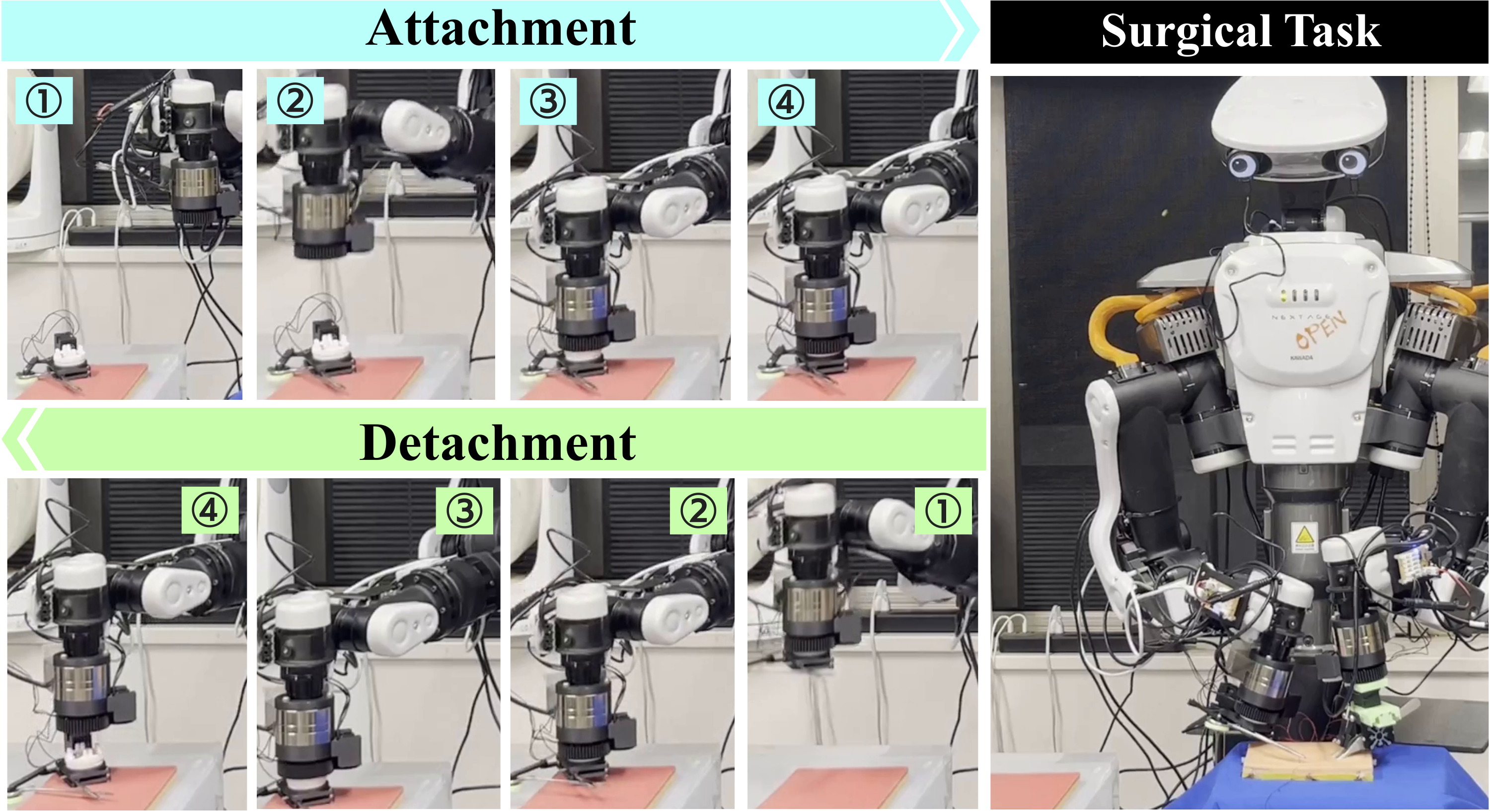}
  \caption{Overview of the operation of the detachable surgical tool system. The images show the tool attachment procedure (top) and detachment procedure (bottom).}
  \label{fig:detach}
\end{figure}

Fig.~\ref{fig:detach} shows active tool attachment and detachment using the proposed system.
We coupled a needle holder module to Nextage Open by driving the side gear with the motor.
After completing the surgical tasks, the robot returned to the docking position and detached from the tool module by rotating the gear in the opposite direction.
To evaluate attachment success rate, we repeated ten attachment trials in which the robot moved to a predefined docking pose.
Attachment was considered successful when the interface was fully mechanically locked and electrical connection through the pogo pins was established, resulting in seven successful trials out of ten (70\%).
\begin{table}[tb]
  \caption{Time of each phase in attachment/detachment on Nextage Open (s).}
  \label{tab:exchange_time}
  \centering
  \resizebox{\linewidth}{!}{%
    \begin{tabular}{lccccc}
      \hline
      Sequence & \shortstack{Approaching \\ motion} & \shortstack{Force-feedback \\ motion} & \shortstack{Mechanical \\ docking} & \shortstack{Software \\ processing wait} & Total \\
      \hline
      Attach & 1.8 & 1.1 & 6.0 & 21.6 & 30.5 \\
      Detach & 3.2 & -- & 4.8 & 23.5 & 31.5 \\
      \hline
    \end{tabular}%
  }
\end{table}

On Nextage Open, the complete attachment and detachment sequences took 30.5~s and 31.5~s, respectively (Table~\ref{tab:exchange_time}).
Robot motion and mechanical docking accounted for 8.9~s during attachment and 8.0~s during detachment, including 6.0~s and 4.8~s of side-gear actuation, respectively.
The remaining 21.6~s and 23.5~s were software processing waits associated with the automatic ROS~2 launch restart.

\subsection{Effect of Linkage Optimization}

\begin{figure}[tb]
  \centering
  \includegraphics[width=0.8\linewidth]{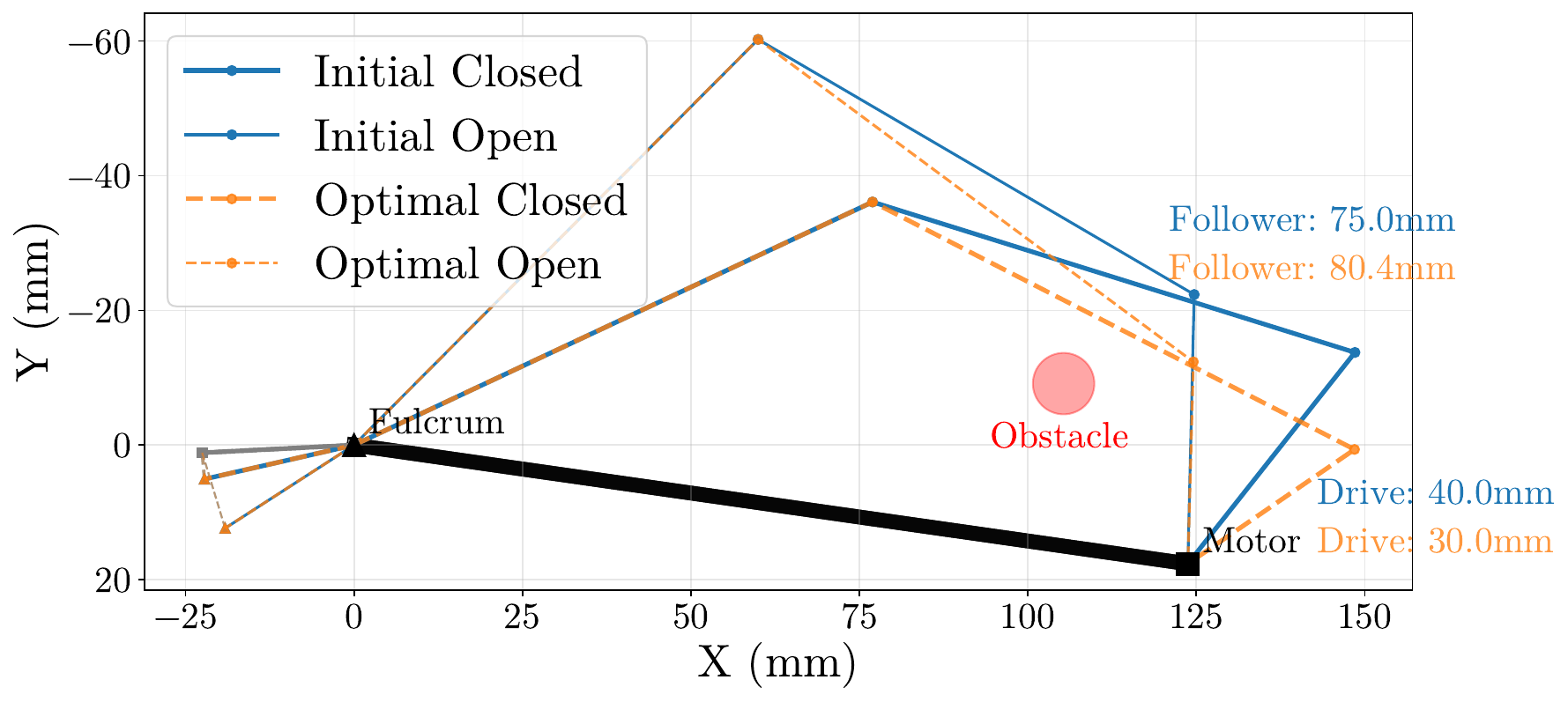} 
  \caption{Comparison of the initial (blue) and optimized (orange) linkage configurations. The optimization increased the moment arm $r$ and theoretically increased MA by a factor of approximately 1.65.}
  \label{fig:linkage_optimized_length}
\end{figure}

\begin{figure}[tb]
  \centering
  \includegraphics[width=0.85\linewidth]{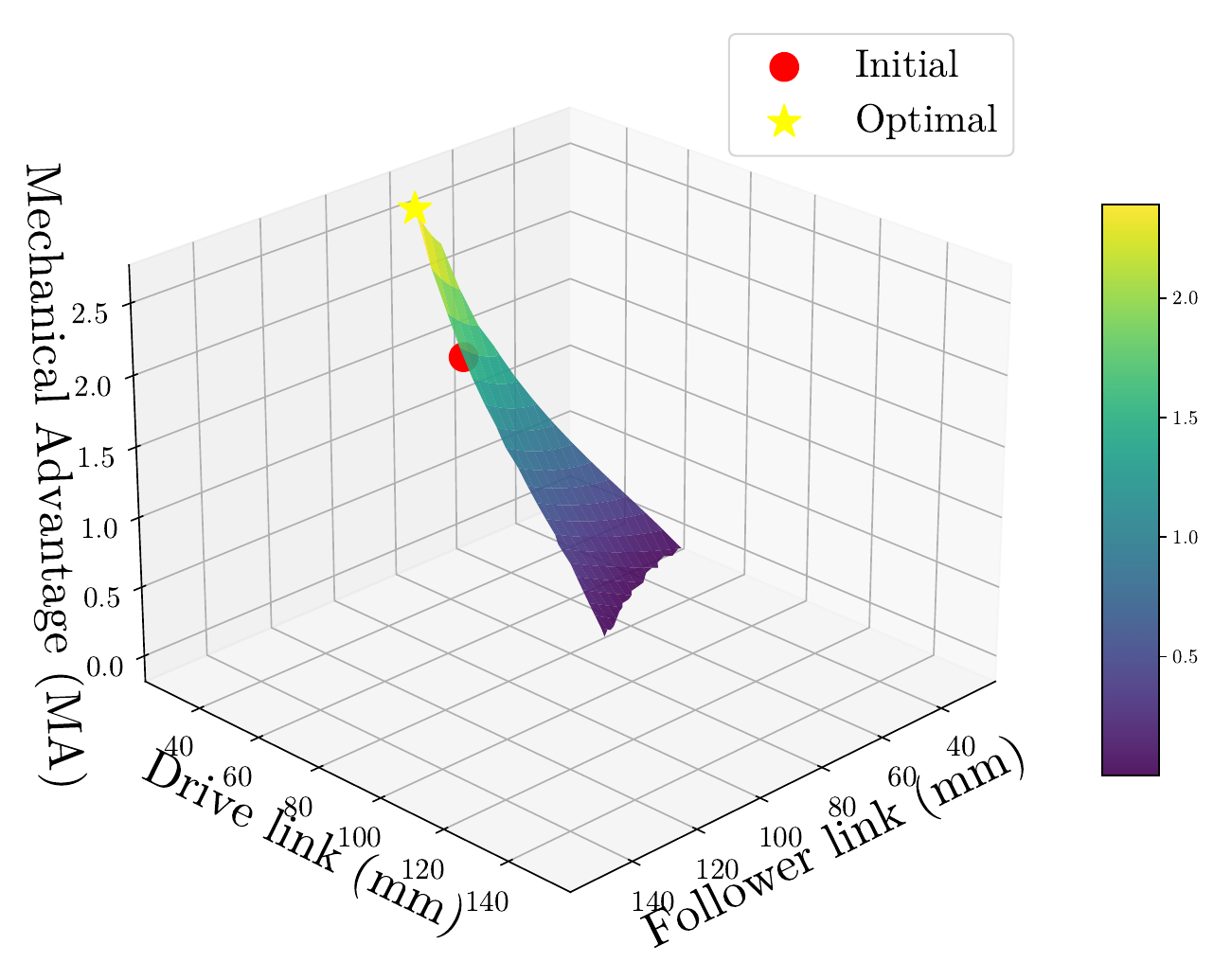}
  \caption{Optimization of the Mechanical Advantage (MA). The surface represents the MA values calculated over the $120 \times 120$ grid search space. The colored surface represents the feasible region satisfying the constraints. The red circle and yellow star indicate the initial and optimal design points, respectively.}
  \label{fig:linkage_mechanism_optimized}
\end{figure}

Fig.~\ref{fig:linkage_optimized_length} shows the initial and optimized linkage configurations.
The linkage optimization yielded a drive-link length of $30.0$~mm and a follower-link length of $80.4$~mm.
As shown in Fig.~\ref{fig:linkage_mechanism_optimized}, the optimal point lies on the boundary of the manufacturing constraint.
The design changes resulting from optimization increased the moment arm $r$ and theoretically increased MA by a factor of approximately 1.65.

At a target effort of $1.0~\mathrm{N\,m}$ and a target closing angle of $2.0~\mathrm{rad}$, the optimized configuration yielded a mean slip force of $4.66 \pm 2.19$~N compared with $1.84 \pm 0.36$~N for the initial configuration.
The five optimized-configuration trials are the same ones included as the corresponding condition in the following subsection.
The difference was statistically significant (Mann--Whitney $U=23.5$, $p=0.028$).

\subsection{Relationship between Target Effort and Needle Slip Force}
\begin{figure}[tb]
  \centering
  \includegraphics[width=0.8\linewidth,trim=12 12 12 12,clip]{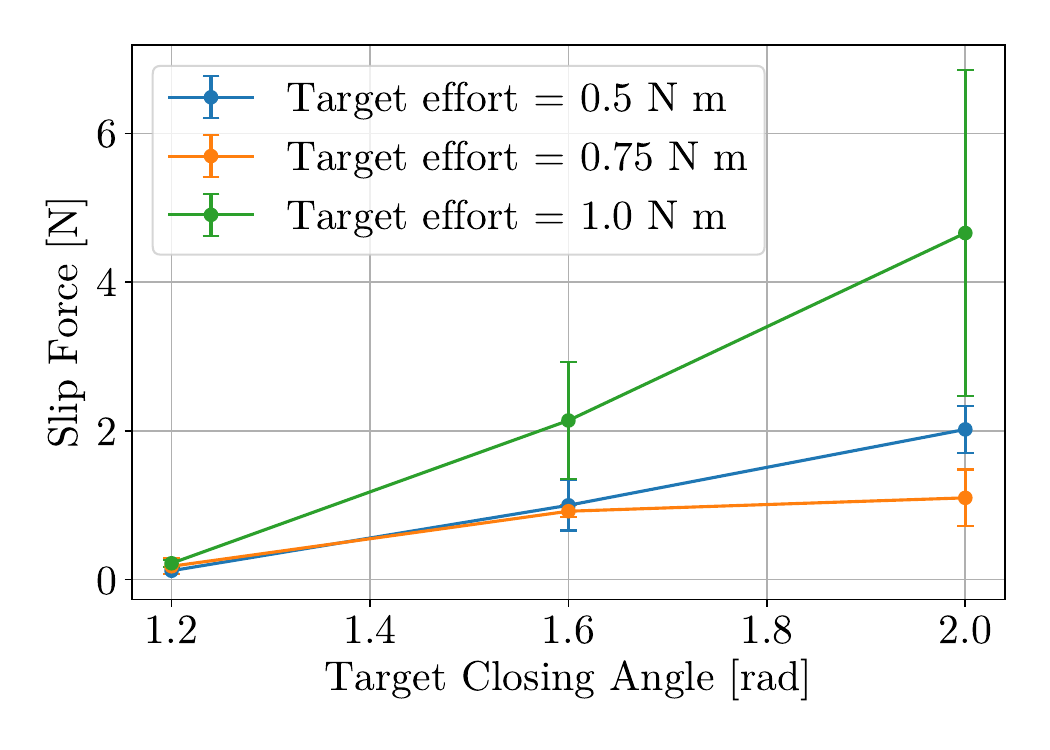}
  \caption{Needle-holder slip force for three target effort levels and three target closing angles measured over 45 trials. Target effort is a torque-equivalent command converted to a goal current limit using the rated stall torque-to-current ratio ($1.15~\mathrm{N\,m/A}$), rather than measured output torque. Error bars indicate the SD over five trials for each condition.}
  \label{fig:slip_force}
\end{figure}

To support stable needle grasping, we measured the relationship between target effort and slip force.
As shown in Fig.~\ref{fig:slip_force}, slip force increased with target closing angle at all target effort levels.
The highest mean slip force was $4.66 \pm 2.19$~N at a target effort of $1.0~\mathrm{N\,m}$ and a target closing angle of $2.0~\mathrm{rad}$.

\section{DISCUSSION}

We have two main limitations regarding clinical deployment and automated tool exchange.
First, the proposed system is a 3D-printed prototype for studying surgical robot autonomy using general-purpose robots within the Surgenoid framework.
For practical clinical deployment, it is required to fabricate the modules using biocompatible materials such as medical-grade metals and develop a sterilizable system configuration.
Second, we propose the tool hardware and an active attachment and detachment system and evaluate their feasibility.
Thus the docking poses are predefined rather than determined from visual feedback.

However, even with these prototype modules, we demonstrated several motions related to surgical tasks with multiple tools in experiments on two robot platforms.
These demonstrations support the feasibility of the proposed system as a research platform for surgical task execution using preprogrammed motions, autonomous actions, and teleoperation.
We also demonstrated active attachment and detachment through a common interface.
These demonstrations support the cross-platform feasibility of the common interface, including its use on a low-cost robot with even a limited payload.
At the high target effort setting, the system completed the manipulation task without observable needle slip within the jaws of the needle holder.
The optimized linkage configuration yielded a significantly greater slip force than the initial one.
These results indicate that the proposed system combines stable tool retention with tool exchange capability.
The system offers a promising approach to the tool retention problem exemplified by undesired needle reorientation during tool use with a dexterous hand in the prior work~\cite{atar2025humanoid}.

Our current implementation restarts the ROS~2 launch process when the set of connected motors changes.
We will eliminate this restart by predefining each tool as a separate ros2\_control hardware component and switching its lifecycle state between active and inactive at runtime through the controller\_manager.
In addition, we will update the robot model without relaunching by running robot\_state\_publisher with use\_robot\_description\_topic:=true and republishing the URDF on the /robot\_description topic.
Eliminating the restart is expected to reduce the software processing waits and thus shorten the overall tool-exchange time.

In future work, we will automate tool exchange using visual feedback.
Specifically, we will try to use AprilTag detection and template matching for visual tool localization enabling a closed-loop system that selects the required tool for a specified task, moves the robot's end effector to the tool's docking pose and switches tools automatically.
Tool-tip positioning errors after reattachment could be addressed at the control level through sensory feedback, such as visual servoing~\cite{paradis2021intermittent}.
We expect this system to support research on surgical autonomy that includes tool selection and exchange.

\section{CONCLUSION}

We proposed and evaluated actively detachable surgical tool modules for skin surgery by general-purpose robots under the Surgenoid concept.
We developed four representative modules based on a classification of skin-surgery tools by drive mechanism and six basic surgical skills.
The system combines a screw coupling, a motor-driven side gear, pogo-pin contacts, robot-specific adapters and a common command interface to enable tool exchange and model and controller reconfiguration within task programs.

In the experiments, the robots performed needle manipulation, knot-tying-related manipulation, thread cutting and tofu incising.
On Nextage Open, complete active attachment and detachment, including robot motion, took 30.5~s and 31.5~s, respectively, including 6.0~s and 4.8~s of side-gear actuation.
These results demonstrate stable tool retention and tool exchange through a common interface across general-purpose robots.

\end{document}